\documentclass[11pt,letterpaper]{article}
\usepackage[T1]{fontenc}
\usepackage[utf8]{inputenc}
\usepackage{lmodern}
\usepackage[margin=1.02in,includefoot,footskip=0.32in]{geometry}
\usepackage{amsmath,amssymb,graphicx,array,booktabs,tabularx}
\usepackage[hidelinks]{hyperref}
\hypersetup{pdftitle={Rollout Endpoint Supervision for Image and Video Generation with Flow Matching},pdfkeywords={image generation, video generation, flow matching, rollout endpoint supervision, Euler integration, dispersion weighting},pdfauthor={Zhihan Gao, Jiaqing Hu, Yaowu Hu, Peng Chen, Zhenyu Gao, Hongjia Wu, Hongxin Zhang}}
\title{\bfseries Rollout Endpoint Supervision for Image and Video Generation with Flow Matching}
\author{\href{mailto:zhihan.gao@quvideo.com}{Zhihan Gao$^{1}$} \quad \href{mailto:jiaqing.hu@quvideo.com}{Jiaqing Hu$^{1}$} \quad \href{mailto:yaowu.hu@quvideo.com}{Yaowu Hu$^{1}$} \quad \href{mailto:peng.chen@quvideo.com}{Peng Chen$^{1}$} \\[0.5em] \href{mailto:zhenyu.gao1@quvideo.com}{Zhenyu Gao$^{1}$} \quad \href{mailto:hongjiawu@zju.edu.cn}{Hongjia Wu$^{2}$} \quad \href{mailto:zhx@zju.edu.cn}{Hongxin Zhang$^{2}$}\\[4pt]
\small $^{1}$ Hangzhou Xiaoying Innovation Technology Co., Ltd., Hangzhou, China\\
\small $^{2}$ State Key Lab of CAD\&CG, Zhejiang University, Hangzhou, China\\
\small Corresponding author: Jiaqing Hu, \href{mailto:jiaqing.hu@quvideo.com}{jiaqing.hu@quvideo.com}}
\date{}
\begin{document}
\maketitle
\begin{abstract}
During sampling, an error in the predicted velocity changes the latent used for the next prediction. We fine-tune flow-matching models with an endpoint loss alongside the standard pointwise velocity loss. During training, we select one interval of a base sampling schedule and split it near its midpoint in noise strength. The model takes two Euler substeps within that interval, using the first update to predict the velocity for the second. We compare the resulting endpoint with the analytical endpoint from the same clean sample and noise realization. We recompute the first prediction during backpropagation. At inference, we use the original sampler and keep the number of velocity evaluations fixed for each step budget. We vary dimension-wise dispersion weighting independently. Across four image models evaluated at 8, 12, 16, and 20 Euler steps on 200 training-set prompts, rollout training lowers Clean-FID in all 16 model-budget pairs with either reduction. The gain averages 6.03 points across the two error-reduction schemes. Averaged over pointwise and rollout training, dispersion weighting lowers Clean-FID in 12 of 16 pairs, by 0.53 points on average across all 16. We evaluate two video models on 100 fixed prompt and first-frame pairs. On Wan2.2-TI2V-5B, both rollout configurations improve consistency, smoothness, and aesthetics relative to standard flow matching at every budget while reducing motion intensity. On LTX-2, dispersion-weighted rollout improves background consistency at every budget while reducing motion smoothness. With one training seed per configuration, these comparisons leave open how much timestep sampling, intermediate-state exposure, endpoint supervision, and training computation each contribute to the gains.
\end{abstract}


\section{Introduction}\label{sec:1}

Diffusion and flow models generate images and videos by repeatedly updating a noisy latent \cite{ref1,ref2,ref3}. Conditional flow matching (FM) trains a velocity field at a state constructed from a clean sample and a noise realization. At inference, the model also determines where it will evaluate that field next. For an Euler sampler, the displacement caused by a given velocity error grows with the length of the step. This displacement changes the state at which the model predicts the next velocity.

\begin{figure}[htbp]
  \centering
  \includegraphics[width=\linewidth,height=.56\textheight,keepaspectratio]{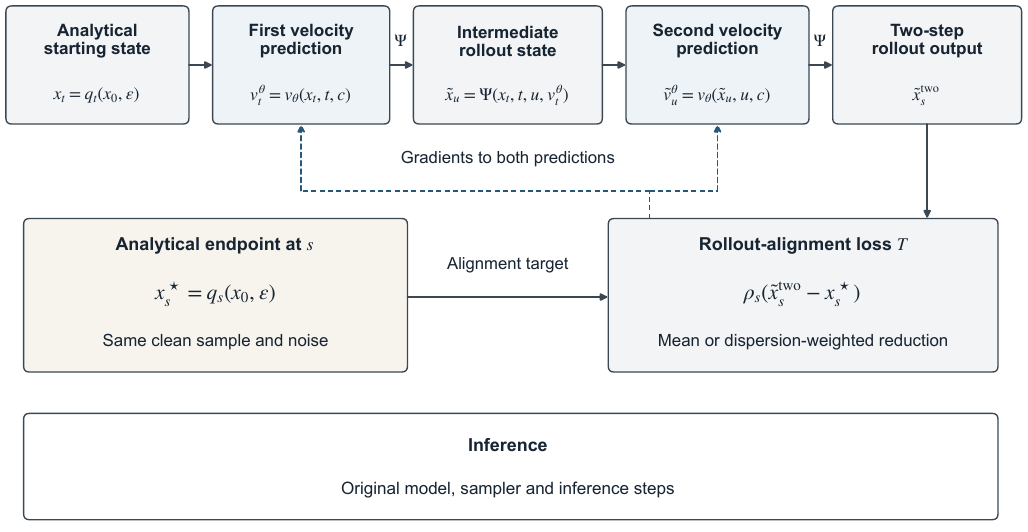}
  \caption{Within one selected base interval, two differentiable Euler substeps carry the analytical starting state $x_t$ to the predicted endpoint $\tilde{x}^{\mathrm{two}}_s$. The target $x_s^\star$ uses the same clean latent and noise draw $(x_0,\epsilon)$. The endpoint loss backpropagates through both model evaluations. Inference uses the original sampler.}
  \label{fig:1}
\end{figure}

We study whether supervising the endpoint of two consecutive Euler updates improves image and video generation at a fixed sampling budget. We select one interval between adjacent times on the base sampling schedule and split it at the interior training-grid point closest to the midpoint in noise strength. Starting from an analytical state, the model takes an Euler substep to that point, evaluates the velocity there, and takes a second substep to the end of the interval (Figure~\ref{fig:1}). This training rollout is partially on-policy because the model produces the input to its second velocity evaluation.

The clean latent and noise realization that define the starting state also determine the target at the end of the interval. This gives us a sample-specific endpoint without a teacher model. We backpropagate its prediction error through both updates and retain the pointwise velocity loss at the start. Only training needs the intermediate velocity. At inference, each model uses its original sampling schedule and number of evaluations.

We vary two choices independently. The first is whether to supervise the rollout endpoint. The second is how to aggregate elementwise errors. Alongside the ordinary mean, we test a reduction that uses the dispersion of errors across spatial, channel, and, for video, frame dimensions to reweight the gradients. We train all four combinations from the same initialization for each backbone and compare them at the same number of optimizer updates.

Across four image backbones and four step budgets, the rollout configurations reduce Clean-FID in every comparison when averaged over the two reductions. The video results depend on what is measured. On Wan2.2-TI2V-5B, gains in consistency and smoothness coincide with lower motion intensity. On LTX-2, the dispersion-weighted rollout improves background consistency, while standard flow matching yields smoother motion. These comparisons use in-domain prompts and conditions and measure the rollout training procedure as a whole.

\section{Related Work}\label{sec:2}

Flow Matching uses conditional probability paths to obtain a tractable, simulation-free objective for vector-field regression \cite{ref2}. We retain this pointwise objective and add a local, differentiable two-step rollout to train on the error across consecutive updates.

Consistency Models learn a function that maps states at different times along the same probability-flow ordinary differential equation (PF-ODE) trajectory to its origin, enabling one-step or multistep generation \cite{ref4}. Consistency Trajectory Models use a pretrained teacher and a numerical PF-ODE solver to construct the training target. They also use a stop-gradient target from an exponential moving average (EMA) of the student network. The resulting model learns a single jump map between arbitrary times and recovers the teacher's score information in the infinitesimal-jump limit \cite{ref5}. Our rollout trains the existing velocity model directly, without a pretrained teacher or a new jump parameterization.

OPSD-V uses on-policy self-distillation to train autoregressive video generators. During training, the student follows its inference-time rollout using its own cache, and the teacher supervises the denoising states the student visits \cite{ref6}. BAgger builds corrective trajectories from the model's own rollouts and iteratively aggregates them to reduce drift in autoregressive video diffusion \cite{ref7}. We supervise a local, differentiable two-step rollout with a conditional-path target constructed from the same \((x_{0},\epsilon)\) pair used for the rollout.

Trajectory-Consistent Flow Matching \cite{ref8} has the training objective closest to ours. Both methods address the mismatch between regressing pointwise velocities during training and integrating them at inference. At each training step, the authors of \cite{ref8} roll out \(K=3\) independent segments with \(S=4\) Euler steps each. They match each rollout's displacement to the displacement between the corresponding points on an analytical conditional path. Their full method also uses auxiliary rectified-flow regression and temporal velocity regularization during training and fourth-order Runge--Kutta (RK4) integration at inference.

We apply trajectory-level supervision to flow-matching models for image and video generation. During training, we take two Euler updates within a single interval between adjacent times on the sampling schedule and construct the target endpoint analytically from the same data--noise pair. We use the original solver at inference. Scout-Refine-Correct \cite{ref9} also trains on states reached by the model and adds scout rollouts and refinement rounds at inference.

We compare the same four supervision configurations in the video and image experiments. For video, we use Wan2.2-TI2V-5B \cite{ref11} from the Wan family \cite{ref10} and run LTX-2 \cite{ref12,ref13} in image-to-video (I2V) mode. For images, we use Qwen-Image 2.1 Base \cite{ref14,ref15}, Z-Image Base \cite{ref16}, FLUX.1-dev \cite{ref17}, and FLUX.2 Klein 4B Base \cite{ref18}. We report image and video results separately.

\section{Flow-Matching Preliminaries}\label{sec:3}

Let \(x_{0}\) be a clean image or video latent and let \(\epsilon\) be the noise used for the current training example. The analytical forward-process state is
\begin{equation}\label{eq:1}
x_{t} = q_{t}(x_{0},\epsilon).
\end{equation}

The condition \(c\) may be empty, or may be a text prompt, a reference image, audio, a pose, a depth map, or a combination thereof.

Notation is summarized in Table~\ref{tab:1}.

\begin{table}[htbp]
  \centering
  \caption{Notation for the pointwise and rollout objectives.}
  \label{tab:1}
  \smallskip
  \small\setlength{\tabcolsep}{4pt}\renewcommand{\arraystretch}{1.10}
  \begin{tabularx}{\linewidth}{@{}l>{\raggedright\arraybackslash}X@{}}
    \toprule
    Symbol & Meaning \\
    \midrule
    $x_{0}$ & Clean image or video latent \\
    $\epsilon$ & Fixed noise realization for the training example \\
    $x_{t}$ & Analytical state constructed from $(x_{0},\epsilon)$ at time $t$ \\
    $\tilde{x}_{u}$ & Model-generated intermediate state after the first prediction and update \\
    $x_{s}^{\star}$ & Analytical endpoint constructed from the same $(x_{0},\epsilon)$ at endpoint $s$ \\
    $F,T$ & Original pointwise loss and two-step endpoint loss \\
    \bottomrule
  \end{tabularx}
\end{table}

For condition \(c\), the model output is
\begin{equation}\label{eq:2}
v_{t}^{\theta} = v_{\theta}\left( x_{t},t,c \right) \equiv f_{\theta}\left( x_{t},\tau(t),c \right)
\end{equation}

Here \(\tau(t)\) is the native time encoding of each backbone. All six models use a velocity parameterization. We absorb model-specific output scaling and preconditioning into \(v_\theta\), so the sampler can integrate the predicted velocity directly.

The differentiable state update is\nopagebreak
\begin{equation}\label{eq:3}
x_{t_{i + 1}} = \Psi\left( x_{t_{i}},t_{i},t_{i + 1},v_{t_{i}}^{\theta} \right),\quad\quad t_{i} > t_{i + 1}
\end{equation}

The map \(\Psi\) denotes a differentiable deterministic step in the chosen time coordinate. The experiments use Euler updates in the native noise schedule of each model.

\subsection{Linear Interpolation Path and Time Coordinates}\label{sec:3.1}

For the linear flow path
\begin{equation}\label{eq:4}
x_{t} = (1 - t)x_{0} + t\epsilon,
\end{equation}

a velocity-prediction model uses
\begin{equation}\label{eq:5}
v^{\star} = \frac{\partial x_{t}}{\partial t} = \epsilon - x_{0}
\end{equation}

For other conditional paths, the target velocity is the corresponding time derivative of \(q_t\). Applying the update to a model that predicts noise or a clean sample would also require converting its output to the sampler direction.

We order the endpoints in the sampling direction. For the linear path, noise strength decreases from \(\sigma_t\) to \(\sigma_u\) to \(\sigma_s\). Each backbone maps these coordinates to its native time inputs \(\tau(t),\tau(u),\tau(s)\).

\section{Method}\label{sec:4}

\subsection{Two-Step Rollout Construction}\label{sec:4.1}

For rollout training, we use a base schedule with 4 to 20 intervals over the full sampling trajectory. We select one eligible interval with endpoints \(t>s\). We split this interval into two Euler substeps at the interior training time \(u\) whose noise level is closest to the arithmetic mean of the two endpoint noise levels (Appendix~\ref{sec:b.3}). This gives \(t>u>s\). For example, splitting all four intervals of a base schedule in two would give eight subintervals. Each training rollout traverses only the two substeps of its selected interval.

The first model evaluation is
\begin{equation}\label{eq:6}
v_{t}^{\theta} = v_{\theta}\left( x_{t},t,c \right)
\end{equation}

and produces the model-generated state
\begin{equation}\label{eq:7}
\tilde{x}_{u} = \Psi\left( x_{t},t,u,v_{t}^{\theta} \right)
\end{equation}

At that state, the model predicts a second velocity
\begin{equation}\label{eq:8}
{\tilde{v}}_{u}^{\theta} = v_{\theta}\left( \tilde{x}_{u},u,c \right)
\end{equation}

and takes a second step to the endpoint
\begin{equation}\label{eq:9}
\tilde{x}_{s}^{\mathrm{two}} = \Psi\left( \tilde{x}_{u},u,s,{\tilde{v}}_{u}^{\theta} \right)
\end{equation}

In the linear path coordinate these Euler updates give \(\tilde{x}_u=x_t-(t-u)v_t^\theta\) and \(\tilde{x}_s^{\mathrm{two}}=\tilde{x}_u-(u-s)\tilde{v}_u^\theta\). The same clean latent and noise realization give the target
\begin{equation}\label{eq:10}
x_{s}^{\star} = q_{s}\left( x_{0},\epsilon \right)
\end{equation}

\subsubsection{Interpretation of the Endpoint}\label{sec:4.1.1}

The analytical intermediate state \(x_u=q_u(x_0,\epsilon)\) lies on the conditional path. The model-generated state \(\tilde{x}_u\) can leave it. The target \(x_s^\star\) specifies where this particular data--noise pair lies at time \(s\). It need not be the exact successor of an off-path state.

For linear flow with a consistent Euler update, the interpretation is exact. With \(v^{\star} = \epsilon - x_{0}\),
\begin{equation}\label{eq:11}
\begin{aligned}
x_{t} - (t - s)v^{\star} & = (1 - t)x_{0} + t\epsilon - (t - s)\left( \epsilon - x_{0} \right) \\
 & = (1 - s)x_{0} + s\epsilon \\
 & = q_{s}\left( x_{0},\epsilon \right) \\
 & = x_{s}^{\star}
\end{aligned}
\end{equation}

On the linear path, predicting the conditional velocity on both substeps recovers the target for any split \(t>u>s\). On a nonlinear path, the endpoint serves as a local approximation when the vector field is locally smooth, the interval is short, and the first-step deviation is moderate.

\subsubsection{Time Encoding at the Intermediate State}\label{sec:4.1.2}

The second call \(f_\theta(\tilde{x}_u,\tau(u),c)\) uses the native time encoding of the selected interior grid point. We keep this encoding even when the first update displaces the latent from \(q_u(x_0,\epsilon)\). Training on neighboring schedule nodes limits the length of the interval. A large first-step error can still give an intermediate state whose effective noise level differs from the nominal value.

\subsection{Core Training Objective}\label{sec:4.2}

We add the endpoint loss to the pointwise flow-matching objective,
\begin{equation}\label{eq:12}
L = F + \lambda T.
\end{equation}

We evaluate \(F\) at \(x_t\). The intermediate prediction receives its supervision through \(T\). The coefficient \(\lambda\) balances velocity and endpoint errors, which have different scales. We set \(\lambda=1\) for all rollout configurations.

The endpoint loss is
\begin{equation}\label{eq:13}
T = \mathcal{R}_{s}\left( \tilde{x}_{s}^{\mathrm{two}} - x_{s}^{\star} \right)
\end{equation}

For the residual \(e_s=\tilde{x}_s^{\mathrm{two}}-x_s^\star\), the reduction \(\mathcal{R}_s\) first applies the following pseudo-Huber penalty to each element:
\begin{equation}\label{eq:14}
\rho_s(e)=2c(s)^2\!\left[\sqrt{1+\frac{e^2}{c(s)^2}}-1\right].
\end{equation}

Appendix~\ref{sec:b} defines \(c(s)\) as a function of endpoint noise strength. The penalty is approximately quadratic for \(|e|\ll c(s)\) and approximately linear for \(|e|\gg c(s)\). We exclude fixed conditioning frames and masked regions before reduction.

The mean and dispersion-weighted variants aggregate the same elementwise penalty. Algorithm~\ref{alg:1} summarizes the rollout.

\subsubsection{Gradient Through the Two Updates}\label{sec:4.2.1}

\begin{table}[htbp]
\centering
\begin{minipage}{\linewidth}
\newcounter{rolloutalgorithm}\refstepcounter{rolloutalgorithm}\label{alg:1}
\noindent\textbf{Algorithm \therolloutalgorithm.} Two-step rollout supervision.\par\smallskip
\small
\noindent\textbf{Input} Clean latent $x_0$, condition $c$, noise $\epsilon$, and base sampling schedule $\mathcal{S}$.\\
\textbf{Output} Updated parameters $\theta$.\par\smallskip
\begin{tabularx}{\linewidth}{@{}rX@{}}
\toprule
1 & Sample one eligible adjacent pair $(t,s)$ from $\mathcal{S}$. Choose the interior training time $u$ whose noise level is closest to $[\sigma(t)+\sigma(s)]/2$. \\
2 & $x_{t} \leftarrow q_{t}\left( x_{0},\epsilon \right)$ \\
3 & \textit{First rollout step} \\
4 & $v_{t}^{\theta} \leftarrow v_{\theta}\left( x_{t},t,c \right)$ \\
5 & $\tilde{x}_{u} \leftarrow \Psi\left( x_{t},t,u,v_{t}^{\theta} \right)$ \\
6 & \textit{Second rollout step} \\
7 & $\tilde{v}_{u}^{\theta} \leftarrow v_{\theta}\left( \tilde{x}_{u},u,c \right)$ \\
8 & $\tilde{x}_{s}^{\mathrm{two}} \leftarrow \Psi\left( \tilde{x}_{u},u,s,\tilde{v}_{u}^{\theta} \right)$ \\
9 & $x_{s}^{\star} \leftarrow q_{s}\left( x_{0},\epsilon \right)$ \\
10 & $T \leftarrow \mathcal{R}_{s}\left( \tilde{x}_{s}^{\mathrm{two}} - x_{s}^{\star} \right)$ \\
11 & $L \leftarrow F + \lambda T$ \\
12 & $\theta \leftarrow \operatorname{OptimizerStep}\left( \theta,\nabla_{\theta}L \right)$ \\
\bottomrule
\end{tabularx}
\end{minipage}
\end{table}

The endpoint gradient passes through both shared-parameter model evaluations. Writing the two contributions explicitly,
\begin{equation}\label{eq:15}
\nabla_\theta T =
\frac{\partial T}{\partial \tilde{x}_s^{\mathrm{two}}}
\left[
  \left.\frac{\partial \tilde{x}_s^{\mathrm{two}}}{\partial \theta}\right|_{\text{second call}}
  + \frac{\partial \tilde{x}_s^{\mathrm{two}}}{\partial \tilde{x}_u}
    \left.\frac{\partial\tilde{x}_u}{\partial\theta}\right|_{\text{first call}}
\right].
\end{equation}

Both predictions receive the endpoint gradient. The implementation obtains the gradient at the intermediate state first, then propagates it through a recomputed first prediction.

With mean reduction on the linear path, the unweighted pointwise loss is
\begin{equation}\label{eq:16}
F = \operatorname{mean}\left[ (v_{\theta}(x_{t},t,c) - (\epsilon - x_{0}))^{2} \right].
\end{equation}

The pointwise term penalizes the first velocity error even when the errors from the two substeps partially cancel at the endpoint. When enabled, the backbone's timestep weight multiplies only \(F\). The archived training commands set this weight to one at every timestep for all six backbones.

\subsubsection{Dimension-Wise Dispersion Weighting}\label{sec:4.2.2}

Dimension-wise dispersion weighting uses stop-gradient dispersion along each spatial, channel, or video-frame dimension to scale the corresponding mean-error gradient. The weighting affects only aggregation and does not directly minimize variance. Appendix~\ref{sec:a} describes the method and illustrates it in Figure~\ref{fig:a1}.

\subsection{Comparison with Inter-Path Consistency}\label{sec:4.3}

A direct step gives \(\tilde{x}_s^{\mathrm{dir}}=\Psi(x_t,t,s,v_t^\theta)\). A consistency loss could instead penalize
\begin{equation}\label{eq:17}
\left\| \tilde{x}_{s}^{\mathrm{dir}} - \tilde{x}_{s}^{\mathrm{two}} \right\|
\end{equation}

The two predictions can agree while both deviate from the conditional path. The rollout loss measures the deviation from \(x_s^\star\), which is determined by the clean sample and noise draw before either prediction is made.

\subsection{Training Configurations and Contrasts}\label{sec:4.4}

Table~\ref{tab:2} crosses pointwise or rollout training with mean or dispersion-weighted error reduction. Within each backbone the configurations share the dataset, initialization, optimizer settings, training seed, and number of updates. Under both pointwise configurations, five backbones sample uniformly from their training timestep grids. LTX-2 draws noise strength from a transformed, shifted logit-normal component with probability 0.9 and a uniform component with probability 0.1. Both rollout configurations draw one eligible interval from the base schedule and take two Euler substeps within it (Appendix~\ref{sec:b.3}). The rollout contrast therefore compares the complete training configurations.

For a fixed backbone and step budget, let \(M_{ab}\) denote the metric for rollout setting \(a\) and weighting setting \(b\). A zero denotes pointwise training or mean reduction, respectively. A one denotes rollout training or dispersion weighting. We compute
\[
\begin{aligned}
\Delta_{\mathrm{roll}} &= \tfrac12[(M_{10}-M_{00})+(M_{11}-M_{01})],\\
\Delta_{\mathrm{disp}} &= \tfrac12[(M_{01}-M_{00})+(M_{11}-M_{10})],\\
\Delta_{\mathrm{int}} &= (M_{11}-M_{01})-(M_{10}-M_{00}).
\end{aligned}
\]
A negative main effect indicates lower Clean-FID. For five of the six VBench metrics, a positive value indicates improved performance on that dimension. We interpret dynamic degree as motion intensity.

\section{Implementation and Computational Cost}\label{sec:5}

The rollout evaluates the velocity at two distinct states, \(x_t\) and \(\tilde{x}_u\). It reuses the prediction at \(x_t\) for the pointwise loss and the first Euler update. Fine-tuning updates the weights of the existing model and preserves its checkpoint format. At each evaluation budget, generation uses the original sampler and the same number of velocity evaluations as standard flow matching.

The first forward pass constructs the intermediate state without storing its gradient graph. The second evaluates the velocity at that state. After backpropagating the endpoint loss to the intermediate state, we repeat the first forward pass and apply both the endpoint gradient and the pointwise loss. This gives three explicit backbone calls per rollout update and one per pointwise update, excluding recomputation inside activation checkpointing. Training is matched by optimizer updates. We report neither wall-clock training time nor peak memory.

We implemented rollout supervision and dispersion weighting in a modified version of DiffSynth-Studio \cite{ref19} (Apache License 2.0). The upstream revision was \href{https://github.com/modelscope/DiffSynth-Studio/commit/fdad57bd94d3fbac8a72c44920dd0a23b719ebb9}{\texttt{fdad57bd}}. The six pipelines use the same objective with their native time encodings.

We trained all six backbones on eight NVIDIA A800 GPUs (80 GB each), using one training sample per GPU and no gradient accumulation. We enabled gradient checkpointing for all six backbones. Training used PyTorch 2.13.0 and CUDA 13.0, with bfloat16 precision for computation.

Tables~\ref{tab:3} and~\ref{tab:6} identify the reported base checkpoints. For LTX-2, the archived training script loads the transformer from \texttt{DiffSynth-Studio/LTX-2-Repackage}. The listed LTX-2 revision identifies the upstream Lightricks model. The training record does not specify the revision of the repackaged transformer.

\section{Results}\label{sec:6}

We evaluate four configurations (Table~\ref{tab:2}) after 4,000 optimizer updates. Within each backbone, we compare pointwise flow matching and rollout training under both mean and dispersion-weighted error reduction. Section~\ref{sec:4.4} defines the contrasts used in the analysis.

\begin{table}[htbp]
  \centering
  \caption{Objectives and error reductions for the four training configurations. FM denotes flow matching and MSE denotes mean squared error.}
  \label{tab:2}
  \smallskip
  \small\setlength{\tabcolsep}{4pt}\renewcommand{\arraystretch}{1.10}
  \begin{tabularx}{\linewidth}{@{}>{\raggedright\arraybackslash}p{0.24\linewidth}>{\raggedright\arraybackslash}p{0.14\linewidth}>{\raggedright\arraybackslash}p{0.25\linewidth}>{\raggedright\arraybackslash}X@{}}
    \toprule
    Configuration & Objective & Reduction of $F$ & Reduction of $T$ \\
    \midrule
    Standard FM & $F$ & Mean squared error & --- \\
    Standard FM with dispersion weighting & $F$ & Dispersion weighting of squared error & --- \\
    Rollout supervision & $F+T$, $\lambda=1$ & Mean squared error & Pseudo-Huber mean, $c_0=0.01$ \\
    Rollout supervision with dispersion weighting & $F+T$, $\lambda=1$ & Dispersion weighting of squared error & Pseudo-Huber dispersion weighting, $c_0=0.01$ \\
    \bottomrule
  \end{tabularx}
\end{table}

\subsection{Image-to-Video Generation Experiments}\label{sec:6.1}

Our in-house training set contains 5,600 video--text pairs and is publicly available. Most videos depict singing or other musical performances and were created from AI-generated images. The dataset includes solo and group performances with facial and body motion, movement in the surrounding scene, lighting changes, and controlled camera motion.

\begin{figure}[htbp]
  \centering
  \includegraphics[width=\linewidth,height=.56\textheight,keepaspectratio]{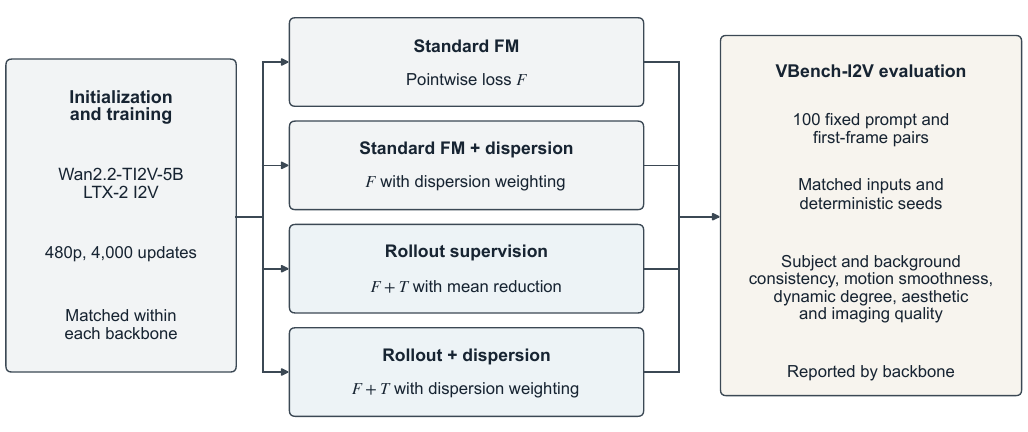}
  \caption{Video-experiment workflow for Wan2.2-TI2V-5B and LTX-2 I2V. The two backbones use separate initialization checkpoints and the shared training settings in Table~\ref{tab:3}. Within each backbone, the four configurations use the same training data and number of updates. Evaluation conditions and seeds are paired across configurations and inference budgets.}
  \label{fig:2}
\end{figure}

We train on 81-frame clips at 832 \(\times\) 480 pixels and condition on the first frame of each clip. Wan2.2-TI2V-5B and LTX-2 I2V use their respective initialization checkpoints and the shared hyperparameters in Table~\ref{tab:3}. Figure~\ref{fig:2} summarizes the workflow.

\begin{table}[htbp]
  \centering
  \caption{Shared video training settings and reported upstream model revisions (first eight hexadecimal characters).}
  \label{tab:3}
  \smallskip
  \small\setlength{\tabcolsep}{4pt}\renewcommand{\arraystretch}{1.10}
  \begin{tabularx}{\linewidth}{@{}l>{\raggedright\arraybackslash}X@{}}
    \toprule
    Hyperparameter & Setting \\
    \midrule
    Upstream checkpoint & Wan-AI/Wan2.2-TI2V-5B and Lightricks/LTX-2 \\
    Upstream revision & \texttt{d85a629f} (Wan) and \texttt{be2e5e40} (LTX-2) \\
    Trainable module & Full diffusion transformer (DiT) \\
    Conditions & Text and first-frame image \\
    Resolution & $832\times480$ \\
    Frames & 81 \\
    Optimizer updates & 4000 \\
    Learning rate & $1 \times 10^{-5}$ \\
    Optimizer & AdamW, weight decay 0.01 \\
    Warmup & 5 optimizer updates \\
    Batch size & 8 (1 per GPU on 8 GPUs) \\
    Gradient accumulation steps & None \\
    Training seed & 42 \\
    \bottomrule
  \end{tabularx}
\end{table}

\subsubsection{Wan2.2-TI2V-5B}\label{sec:6.1.1}

\begin{figure}[htbp]
  \centering
  \includegraphics[width=\linewidth,height=.56\textheight,keepaspectratio]{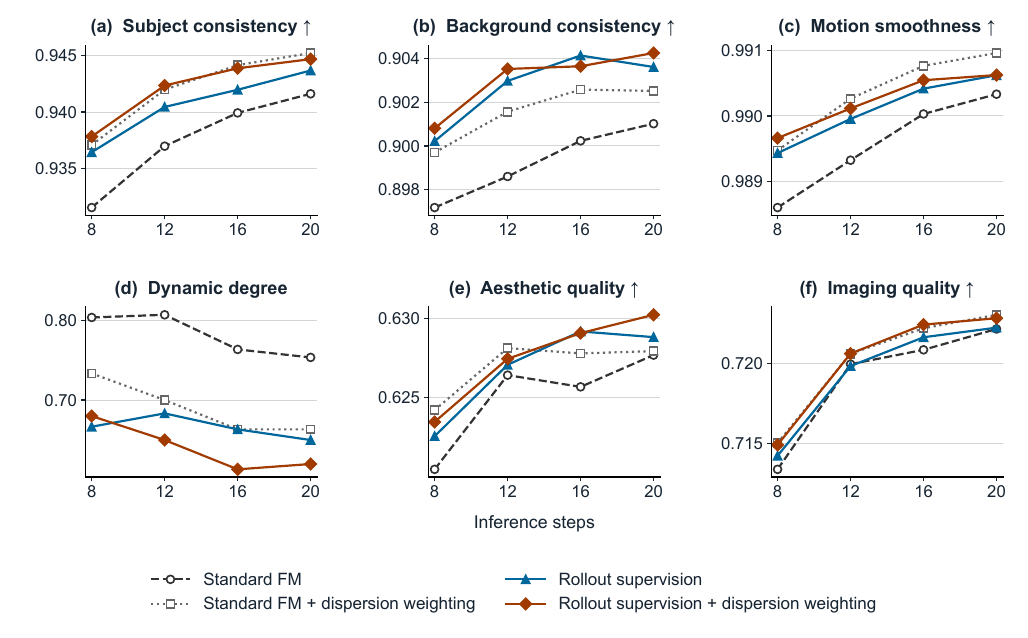}
  \caption{VBench-I2V metric scores for Wan2.2-TI2V-5B at 8, 12, 16, and 20 Euler steps with classifier-free guidance (CFG) set to 5. Panels (a)--(f) show subject consistency, background consistency, motion smoothness, dynamic degree, aesthetic quality and imaging quality, respectively. Dynamic degree measures motion intensity and is shown without a higher-is-better marker. The other five metrics are higher-is-better.}
  \label{fig:3}
\end{figure}

We evaluate six VBench-I2V metrics \cite{ref20,ref21} on 100 fixed in-domain conditions, each consisting of a text prompt and a first-frame image. Three sampling seeds per condition give 300 videos per configuration and step budget. We reuse the same conditions and seeds across configurations and budgets. We generate 81-frame videos at 480p and 15 frames per second with Euler sampling, classifier-free guidance (CFG) of 5.0, and 8, 12, 16, or 20 steps. Five metrics score aspects of visual quality or consistency. Dynamic degree measures motion intensity. Table~\ref{tab:4} and Figure~\ref{fig:3} report the results.

\begin{table}[htbp]
  \centering
  \caption{VBench-I2V scores for Wan2.2-TI2V-5B. Each value averages 300 videos from 100 in-domain conditions and three sampling seeds per condition. Conditions and seeds are paired across configurations and budgets. The table reports means only. DW denotes dispersion weighting. Higher is better for the five metrics marked with an arrow. Dynamic degree measures motion intensity.}
  \label{tab:4}
  \smallskip
  \small\setlength{\tabcolsep}{3pt}\renewcommand{\arraystretch}{1.10}
  \begin{tabularx}{\linewidth}{@{}>{\raggedright\arraybackslash}Xrrrrrr@{}}
    \toprule
    Method & \shortstack[r]{Subject\\consist.\,$\uparrow$} & \shortstack[r]{Backgr.\\consist.\,$\uparrow$} & \shortstack[r]{Motion\\smooth.\,$\uparrow$} & \shortstack[r]{Dynamic\\degree} & \shortstack[r]{Aesthetic\\quality\,$\uparrow$} & \shortstack[r]{Imaging\\quality\,$\uparrow$} \\
    \midrule
    \multicolumn{7}{@{}l}{\textit{8 steps}} \\
    Standard FM & 0.931530 & 0.897178 & 0.988607 & 0.803333 & 0.620504 & 0.713353 \\
    Standard FM + DW & 0.937074 & 0.899700 & 0.989475 & 0.733333 & 0.624225 & 0.715010 \\
    Rollout & 0.936434 & 0.900218 & 0.989435 & 0.666667 & 0.622585 & 0.714207 \\
    Rollout + DW & 0.937821 & 0.900806 & 0.989663 & 0.680000 & 0.623483 & 0.714891 \\
    \midrule
    \multicolumn{7}{@{}l}{\textit{12 steps}} \\
    Standard FM & 0.936970 & 0.898600 & 0.989327 & 0.806667 & 0.626420 & 0.719977 \\
    Standard FM + DW & 0.941981 & 0.901567 & 0.990263 & 0.700000 & 0.628119 & 0.720633 \\
    Rollout & 0.940445 & 0.902977 & 0.989954 & 0.683333 & 0.627068 & 0.719858 \\
    Rollout + DW & 0.942342 & 0.903525 & 0.990114 & 0.650000 & 0.627445 & 0.720644 \\
    \midrule
    \multicolumn{7}{@{}l}{\textit{16 steps}} \\
    Standard FM & 0.939918 & 0.900234 & 0.990030 & 0.763333 & 0.625684 & 0.720881 \\
    Standard FM + DW & 0.944144 & 0.902579 & 0.990762 & 0.663333 & 0.627783 & 0.722238 \\
    Rollout & 0.941966 & 0.904141 & 0.990415 & 0.663333 & 0.629163 & 0.721671 \\
    Rollout + DW & 0.943871 & 0.903649 & 0.990543 & 0.613333 & 0.629059 & 0.722467 \\
    \midrule
    \multicolumn{7}{@{}l}{\textit{20 steps}} \\
    Standard FM & 0.941610 & 0.901018 & 0.990331 & 0.753333 & 0.627679 & 0.722192 \\
    Standard FM + DW & 0.945225 & 0.902520 & 0.990957 & 0.663333 & 0.627928 & 0.723086 \\
    Rollout & 0.943674 & 0.903615 & 0.990619 & 0.650000 & 0.628808 & 0.722276 \\
    Rollout + DW & 0.944681 & 0.904256 & 0.990622 & 0.620000 & 0.630210 & 0.722871 \\
    \bottomrule
  \end{tabularx}
\end{table}

\begin{figure}[htbp]
  \centering
  \includegraphics[width=119mm]{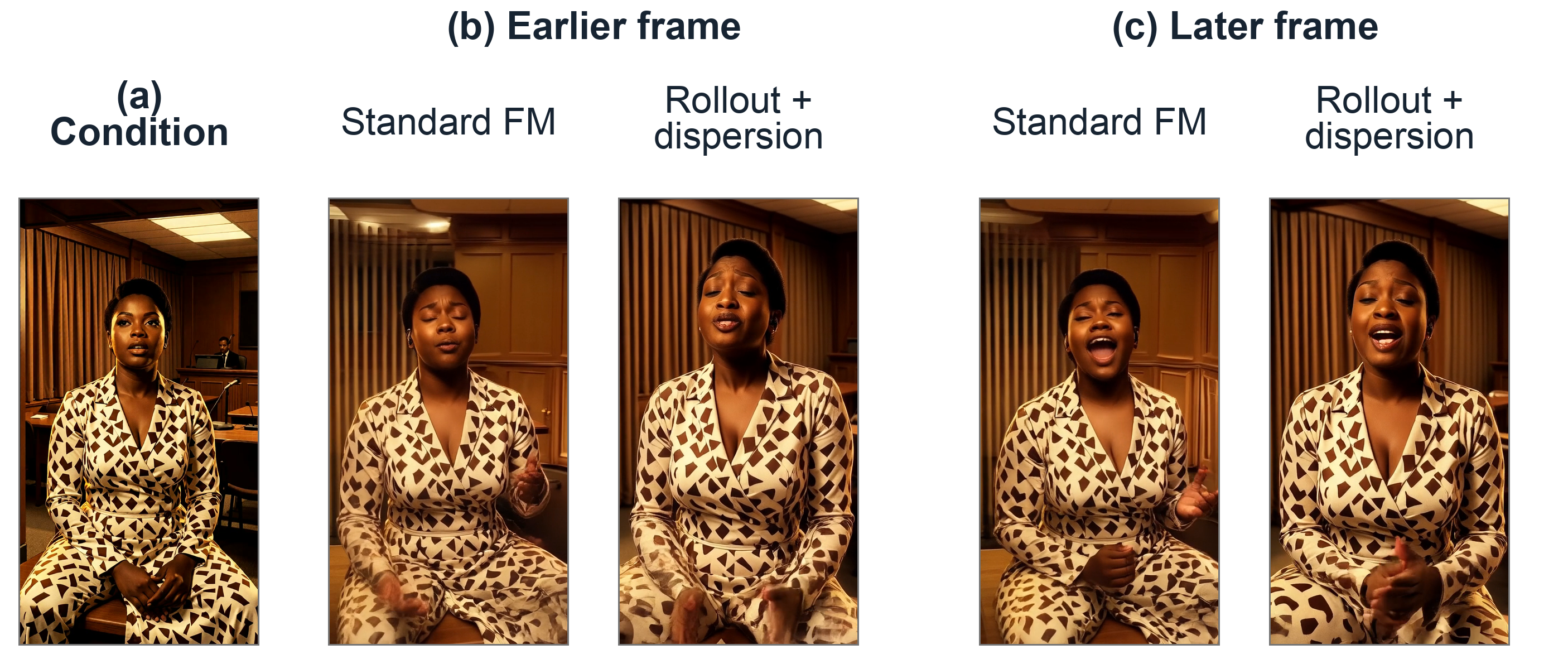}
  \caption{Wan2.2-TI2V-5B video generation at 12 Euler steps. Panel (a) shows the conditioning first frame supplied to both runs. Panels (b) and (c) show generated frames 60 and 80, respectively, counting from zero. In each pair, standard FM is on the left and rollout supervision with dispersion weighting is on the right. Both outputs preserve the subject, with differences in the garment motifs, cuffs and waist seams. These stills illustrate local structure only.}
  \label{fig:4}
\end{figure}

At every step count, both rollout variants exceed standard FM on subject consistency, background consistency, motion smoothness, and aesthetic quality. Dynamic degree falls for both variants at every budget. Imaging quality also increases in seven of eight comparisons with standard FM. The exception is rollout supervision with mean reduction at 12 steps (0.719858 versus 0.719977). Figure~\ref{fig:4} compares frames from matched videos.

\clearpage
\subsubsection{LTX-2 I2V}\label{sec:6.1.2}

\begin{figure}[htbp]
  \centering
  \includegraphics[width=\linewidth,height=.56\textheight,keepaspectratio]{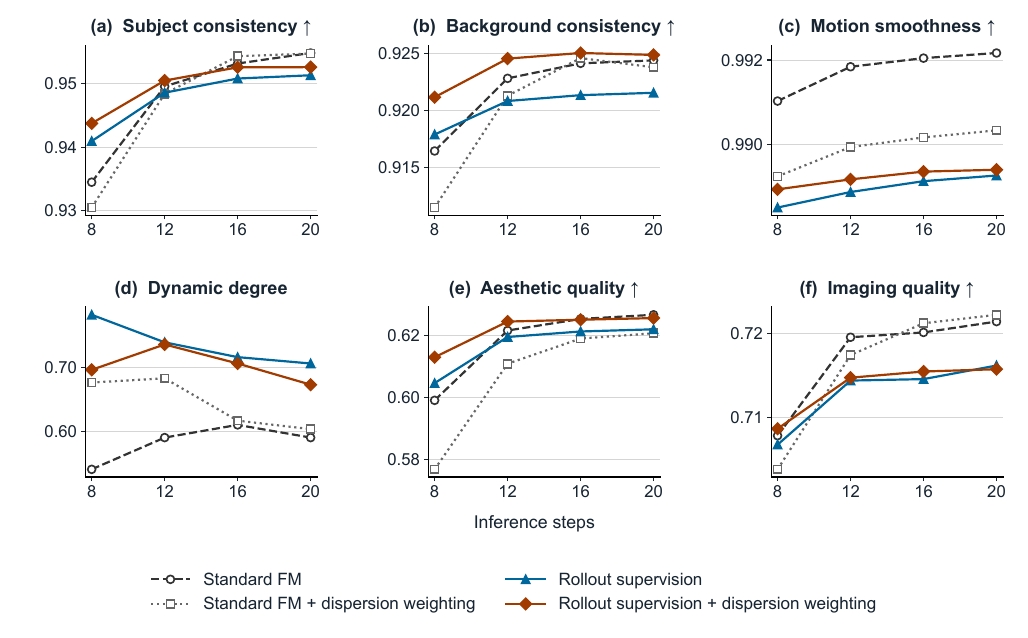}
  \caption{VBench-I2V scores for LTX-2 I2V at 8, 12, 16, and 20 Euler steps with CFG 4. Panels (a)--(f) show subject consistency, background consistency, motion smoothness, dynamic degree, aesthetic quality and imaging quality, respectively. Dynamic degree measures motion intensity and is shown without a higher-is-better marker. The other five metrics are higher-is-better.}
  \label{fig:5}
\end{figure}

For LTX-2 I2V \cite{ref12,ref13}, we use the training settings in Table~\ref{tab:3} and the same 100 conditions as for Wan2.2-TI2V-5B. Each condition has three sampling seeds, paired across configurations and step counts within each backbone. We generate 81-frame videos at 24 frames per second with Euler sampling, CFG 4, and 8, 12, 16, or 20 steps, yielding 300 videos per configuration at each budget. Table~\ref{tab:5} and Figure~\ref{fig:5} report the results.

\begin{table}[htbp]
  \centering
  \caption{VBench-I2V scores for LTX-2 I2V. Each value averages 300 videos from 100 in-domain conditions and three sampling seeds per condition. Conditions and seeds are paired across configurations and budgets. The table reports means only. DW denotes dispersion weighting. Higher is better for the five metrics marked with an arrow. Dynamic degree measures motion intensity.}
  \label{tab:5}
  \smallskip
  \small\setlength{\tabcolsep}{3pt}\renewcommand{\arraystretch}{1.10}
  \begin{tabularx}{\linewidth}{@{}>{\raggedright\arraybackslash}Xrrrrrr@{}}
    \toprule
    Method & \shortstack[r]{Subject\\consist.\,$\uparrow$} & \shortstack[r]{Backgr.\\consist.\,$\uparrow$} & \shortstack[r]{Motion\\smooth.\,$\uparrow$} & \shortstack[r]{Dynamic\\degree} & \shortstack[r]{Aesthetic\\quality\,$\uparrow$} & \shortstack[r]{Imaging\\quality\,$\uparrow$} \\
    \midrule
    \multicolumn{7}{@{}l}{\textit{8 steps}} \\
    Standard FM & 0.934484 & 0.916465 & 0.991032 & 0.540000 & 0.599160 & 0.707884 \\
    Standard FM + DW & 0.930483 & 0.911527 & 0.989252 & 0.676667 & 0.576901 & 0.703888 \\
    Rollout & 0.940960 & 0.917900 & 0.988516 & 0.783333 & 0.604711 & 0.706814 \\
    Rollout + DW & 0.943763 & 0.921158 & 0.988946 & 0.696667 & 0.613058 & 0.708703 \\
    \midrule
    \multicolumn{7}{@{}l}{\textit{12 steps}} \\
    Standard FM & 0.949587 & 0.922806 & 0.991842 & 0.590000 & 0.621684 & 0.719568 \\
    Standard FM + DW & 0.948430 & 0.921288 & 0.989945 & 0.683333 & 0.610970 & 0.717452 \\
    Rollout & 0.948602 & 0.920827 & 0.988883 & 0.740000 & 0.619595 & 0.714425 \\
    Rollout + DW & 0.950516 & 0.924529 & 0.989182 & 0.736667 & 0.624571 & 0.714767 \\
    \midrule
    \multicolumn{7}{@{}l}{\textit{16 steps}} \\
    Standard FM & 0.953209 & 0.924117 & 0.992046 & 0.610000 & 0.625420 & 0.720138 \\
    Standard FM + DW & 0.954361 & 0.924573 & 0.990172 & 0.616667 & 0.619087 & 0.721225 \\
    Rollout & 0.950838 & 0.921338 & 0.989139 & 0.716667 & 0.621372 & 0.714598 \\
    Rollout + DW & 0.952605 & 0.925018 & 0.989365 & 0.706667 & 0.625167 & 0.715498 \\
    \midrule
    \multicolumn{7}{@{}l}{\textit{20 steps}} \\
    Standard FM & 0.954865 & 0.924373 & 0.992167 & 0.590000 & 0.626755 & 0.721428 \\
    Standard FM + DW & 0.954777 & 0.923770 & 0.990340 & 0.603333 & 0.620799 & 0.722231 \\
    Rollout & 0.951354 & 0.921544 & 0.989273 & 0.706667 & 0.622076 & 0.716209 \\
    Rollout + DW & 0.952636 & 0.924852 & 0.989409 & 0.673333 & 0.625694 & 0.715773 \\
    \bottomrule
  \end{tabularx}
\end{table}

\begin{figure}[htbp]
  \centering
  \includegraphics[width=119mm]{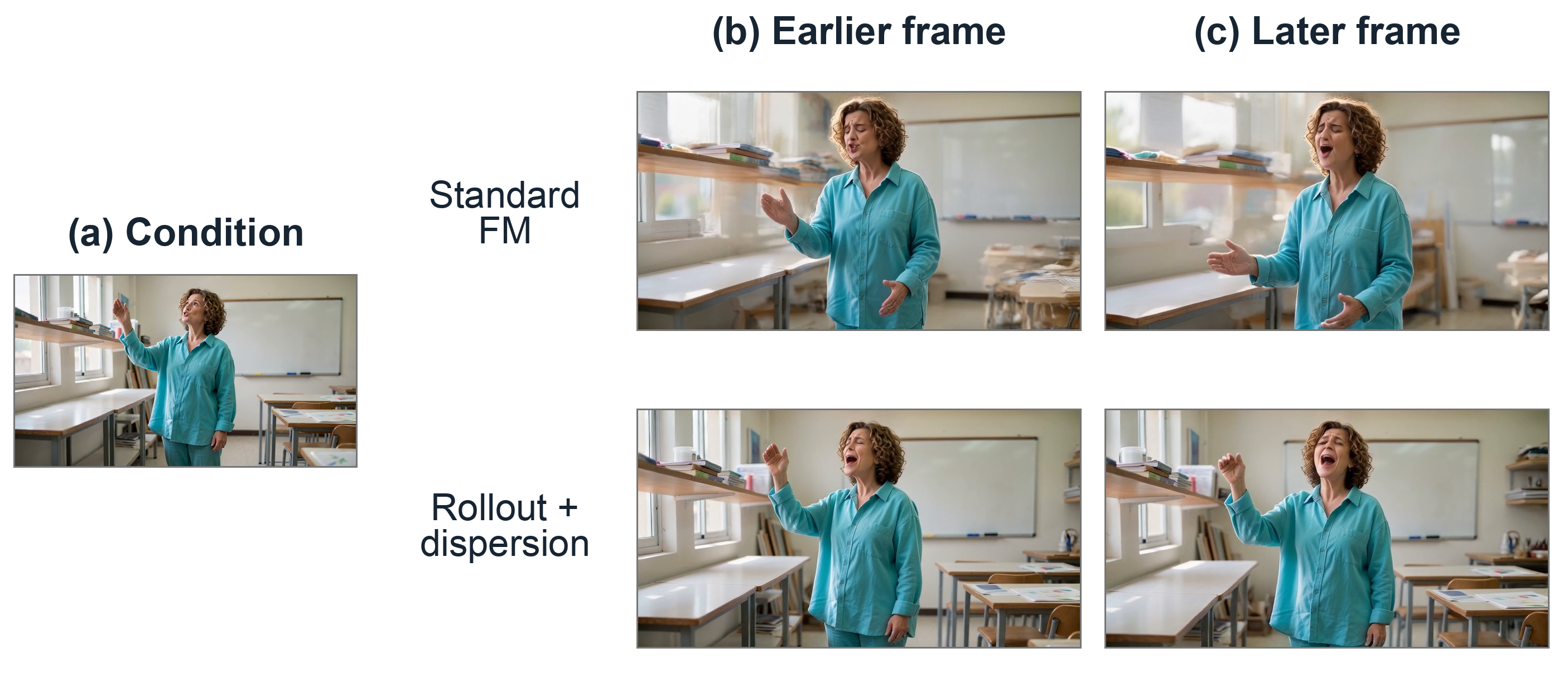}
  \caption{LTX-2 video generation at 16 Euler steps. Panel (a) shows the conditioning first frame supplied to both runs. Panels (b) and (c) show generated frames 40 and 80, respectively, counting from zero. The upper row uses standard FM and the lower row uses rollout supervision with dispersion weighting. Differences appear along the windowsill, desks and whiteboard. These stills illustrate background structure at matched times.}
  \label{fig:6}
\end{figure}

Dispersion-weighted rollout gives the highest background consistency at all four step counts. At 8 and 12 steps, its subject consistency and aesthetic quality also exceed standard FM. At 16 and 20 steps, its aesthetic quality falls below standard FM, and both rollout configurations score below standard FM on subject consistency. At 8 steps, rollout with mean reduction also improves subject consistency, background consistency, and aesthetic quality over standard FM. Standard FM has the highest motion smoothness at every budget. Figure~\ref{fig:6} shows frames generated from the same conditioning input.

\clearpage
We apply the contrasts in Section~\ref{sec:4.4} separately at each step budget. The rollout contrast compares the two training configurations averaged over error reductions. It can differ from a direct comparison of either rollout variant with standard FM.

For Wan2.2-TI2V-5B, the rollout contrast is positive at 8, 12, 16, and 20 steps for both subject consistency (+0.0028, +0.0019, +0.0009, +0.0008) and background consistency (+0.0021, +0.0032, +0.0025, +0.0022). Dynamic degree falls at all four budgets (\ensuremath{-}0.095, \ensuremath{-}0.087, \ensuremath{-}0.075, \ensuremath{-}0.073). The contrast is positive at three budgets for motion smoothness and aesthetic quality and at two for imaging quality. For these last three metrics, the four negative contrasts each have magnitude below 0.0001.

Dispersion weighting raises the mean score for each of the five higher-is-better metrics on Wan2.2-TI2V-5B at every budget and lowers dynamic degree by 0.028 to 0.075. The largest absolute interaction is about 0.0042 for the five quality and consistency metrics and 0.0833 for dynamic degree. For example, at 8 steps adding rollout raises subject consistency by 0.0049 with mean reduction and by 0.0007 with dispersion weighting.

\begin{samepage}
For LTX-2 at 8 steps, the rollout contrast is positive for subject consistency (+0.0099), \mbox{background} consistency (+0.0055), aesthetic quality (+0.0209), and imaging quality (+0.0019). Motion smoothness decreases (\ensuremath{-}0.0014) and dynamic degree increases (+0.1317).\par
\end{samepage}

The rollout contrast for aesthetic quality remains positive at 12, 16, and 20 steps (+0.0058, +0.0010, +0.0001). At 12 steps the contrasts for subject and background consistency are both about +0.0006. At 16 and 20 steps they turn negative for both subject consistency (\ensuremath{-}0.0021, \ensuremath{-}0.0028) and background consistency (\ensuremath{-}0.0012, \ensuremath{-}0.0009). Across all four budgets, dynamic degree rises by 0.093 to 0.132 and motion smoothness falls by 0.0014 to 0.0019.

At 8 steps on LTX-2, dispersion weighting has a negative main effect for all five higher-is-better metrics (approximately \ensuremath{-}0.0070 to \ensuremath{-}0.0006). Its direction depends on the training objective. For example, it lowers background consistency under standard FM and raises it under rollout training. At 12, 16, and 20 steps, the weighting contrast is positive for subject consistency (+0.0004 to +0.0015) and background consistency (+0.0011 to +0.0021). It is negative for aesthetic quality (\ensuremath{-}0.0029 to \ensuremath{-}0.0012) and motion smoothness (about \ensuremath{-}0.0008).

For background consistency, the interaction is +0.0032 at 16 steps and +0.0039 at 20, larger in magnitude than either main effect. At 20 steps, only dispersion-weighted rollout exceeds the standard FM baseline on this metric. The same configuration scores below standard FM on motion smoothness and imaging quality at that budget.

\subsection{Text-to-Image Generation}\label{sec:6.2}

The in-house image--text training set contains 4,500 pairs, including 2,500 person images and 2,000 scene images. The person subset covers fine-grained conditions, including two- and three-person compositions, poses, framing, clothing, and lighting. The scene subset includes natural landscapes, streets, interiors, and architectural environments. All models use full-parameter 720p training. Horizontal and vertical samples use 1,280 \(\times\) 720 and 720 \(\times\) 1,280 resolutions, respectively, with a maximum of 921,600 pixels. The text encoder and variational autoencoder (VAE) remain frozen. Table~\ref{tab:6} lists the training settings for each model.

\begin{table}[htbp]
  \centering
  \caption{Image-model initialization checkpoints. For all four models, the full diffusion transformer is trained at 720p for 4,000 updates with a flow-matching schedule. Qwen-Image 2.1 Base uses a resolution-dependent dynamic shift. Revisions are the first eight hexadecimal characters of the resolved commit IDs.}
  \label{tab:6}
  \smallskip
  \small\setlength{\tabcolsep}{3pt}\renewcommand{\arraystretch}{1.10}
  \begin{tabularx}{\linewidth}{@{}>{\raggedright\arraybackslash}p{0.26\linewidth}>{\raggedright\arraybackslash}Xl@{}}
    \toprule
    Model & Checkpoint repository & Revision \\
    \midrule
    Qwen-Image 2.1 Base & \texttt{Qwen/\allowbreak Qwen-\allowbreak Image-\allowbreak 2.1} & \texttt{45ee1344} \\
    Z-Image Base & \texttt{Tongyi-\allowbreak MAI/\allowbreak Z-\allowbreak Image} & \texttt{77e77d0c} \\
    FLUX.1-dev & \texttt{black-\allowbreak forest-\allowbreak labs/\allowbreak FLUX.1-\allowbreak dev} & \texttt{31e853b1} \\
    FLUX.2 Klein 4B Base & \texttt{black-\allowbreak forest-\allowbreak labs/\allowbreak FLUX.2-\allowbreak klein-\allowbreak base-\allowbreak 4B} & \texttt{b015ee8a} \\
    \bottomrule
  \end{tabularx}
\end{table}

The four image backbones use AdamW with a learning rate of \(10^{-5}\), weight decay of 0.01, five warmup updates, gradient checkpointing, and gradient clipping at norm 1.0. Each run uses seed 42 and an effective batch size of eight, with one sample per GPU and no gradient accumulation.

\subsubsection{Clean-FID Results}\label{sec:6.2.1}

\begin{figure}[htbp]
  \centering
  \includegraphics[width=\linewidth,height=.56\textheight,keepaspectratio]{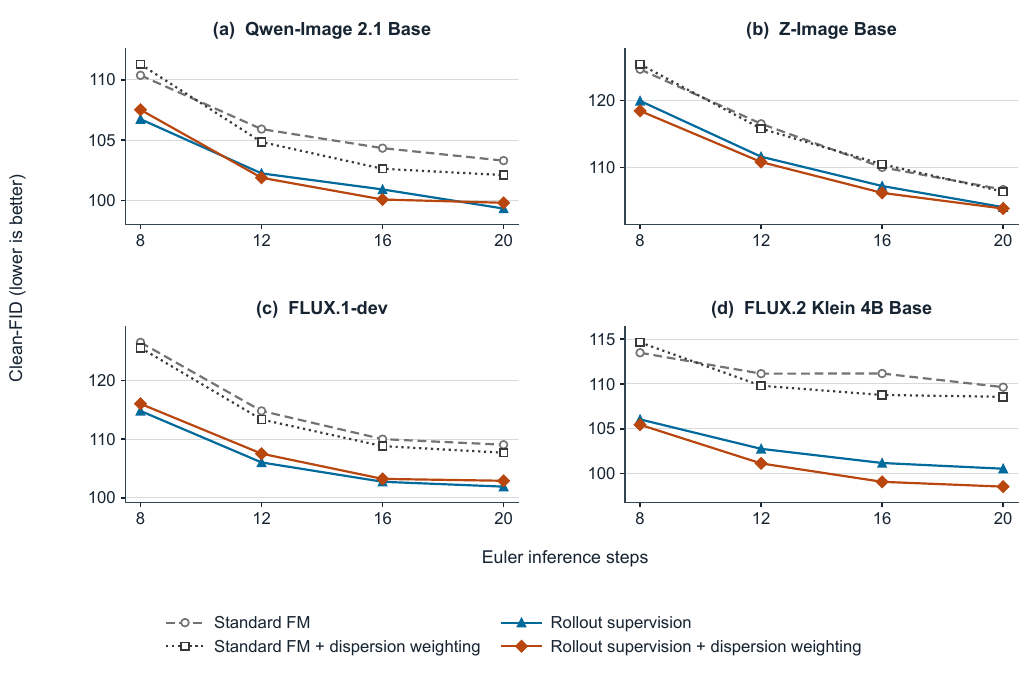}
  \caption{Clean-FID, a variant of the Fréchet Inception Distance, at 8, 12, 16, and 20 Euler steps. Lower values are better. Dashed lines with open circles denote standard FM, and dotted lines with open squares denote standard FM with dispersion weighting. Solid lines with triangles denote rollout supervision, and solid lines with diamonds denote rollout supervision with dispersion weighting. Panels (a)--(d) show Qwen-Image 2.1 Base, Z-Image Base, FLUX.1-dev and FLUX.2 Klein 4B Base, respectively. Each panel uses an independent vertical range. The curves use the full-precision evaluation scores summarized in Table~\ref{tab:7} and correspond to a single training run with seed 42.}
  \label{fig:7}
\end{figure}

We compute the Fr\'echet Inception Distance using Clean-FID \cite{ref22} (version 0.1.35, clean mode, MPS backend). Each score compares 200 generated images against reference statistics from all 4,500 training images. Across configurations and budgets, we reuse the same 200 training-set prompts and their sampling seeds (1--200). These comparisons measure in-domain performance. Each inference configuration uses the checkpoint after 4,000 optimizer updates. All four models use Euler sampling with classifier-free guidance (CFG) set to 1 at 8, 12, 16, and 20 steps. Qwen-Image 2.1 Base generates at \(1{,}280\times704\) pixels with a resolution-dependent dynamic-shift schedule. Its last Euler update takes the noise level from 0.02 to zero. The other three models generate at \(1{,}280\times720\) pixels. Table~\ref{tab:7} lists the resulting Clean-FID values, and Figure~\ref{fig:7} plots them against inference budget.

\begin{table}[htbp]
  \centering
  \caption{Clean-FID for 200 generated images per configuration and step count. Prompts and reference statistics come from the training set. All checkpoints use 4,000 updates and a single training seed (42). Scores are rounded to two decimal places. Bold denotes the lowest score for each backbone and budget. DW denotes dispersion weighting.}
  \label{tab:7}
  \smallskip
  \small\setlength{\tabcolsep}{3pt}\renewcommand{\arraystretch}{1.10}
  \begin{tabularx}{\linewidth}{@{}>{\raggedright\arraybackslash}Xrrrr@{}}
    \toprule
    Training configuration & 8 steps & 12 steps & 16 steps & 20 steps \\
    \midrule
    \multicolumn{5}{@{}l}{\textit{Qwen-Image 2.1 Base}} \\
    Standard FM & 110.37 & 105.91 & 104.33 & 103.30 \\
    Standard FM + DW & 111.29 & 104.84 & 102.62 & 102.10 \\
    Rollout & \textbf{106.74} & 102.24 & 100.91 & \textbf{99.32} \\
    Rollout + DW & 107.52 & \textbf{101.88} & \textbf{100.07} & 99.80 \\
    \midrule
    \multicolumn{5}{@{}l}{\textit{Z-Image Base}} \\
    Standard FM & 124.64 & 116.53 & 110.05 & 106.75 \\
    Standard FM + DW & 125.38 & 115.81 & 110.51 & 106.44 \\
    Rollout & 119.94 & 111.64 & 107.28 & 104.13 \\
    Rollout + DW & \textbf{118.45} & \textbf{110.85} & \textbf{106.25} & \textbf{103.92} \\
    \midrule
    \multicolumn{5}{@{}l}{\textit{FLUX.1-dev}} \\
    Standard FM & 126.46 & 114.79 & 109.99 & 109.04 \\
    Standard FM + DW & 125.53 & 113.33 & 108.79 & 107.67 \\
    Rollout & \textbf{114.78} & \textbf{106.02} & \textbf{102.73} & \textbf{101.90} \\
    Rollout + DW & 116.00 & 107.51 & 103.22 & 102.90 \\
    \midrule
    \multicolumn{5}{@{}l}{\textit{FLUX.2 Klein 4B Base}} \\
    Standard FM & 113.47 & 111.15 & 111.16 & 109.64 \\
    Standard FM + DW & 114.63 & 109.80 & 108.77 & 108.57 \\
    Rollout & 106.05 & 102.77 & 101.19 & 100.56 \\
    Rollout + DW & \textbf{105.45} & \textbf{101.15} & \textbf{99.10} & \textbf{98.56} \\
    \bottomrule
  \end{tabularx}
\end{table}

Both rollout variants lower Clean-FID relative to standard FM for all 16 combinations of backbone and step count. Averaged across step counts, the reductions for rollout with mean and dispersion-weighted aggregation are respectively 3.68 and 3.66 points for Qwen-Image 2.1 Base, 3.75 and 4.62 for Z-Image Base, 8.71 and 7.66 for FLUX.1-dev, and 8.71 and 10.29 for FLUX.2 Klein 4B Base. Adding dispersion weighting to standard FM on its own lowers Clean-FID in 12 of 16 comparisons.

We use the archived evaluation scores at full precision to plot the curves and compute all contrasts and summary means. We round only the reported values. Since both the generation prompts and reference images come from the training set, these scores measure how closely the generated images match that in-domain distribution.

\begin{figure}[htbp]
  \centering
  \includegraphics[width=119mm]{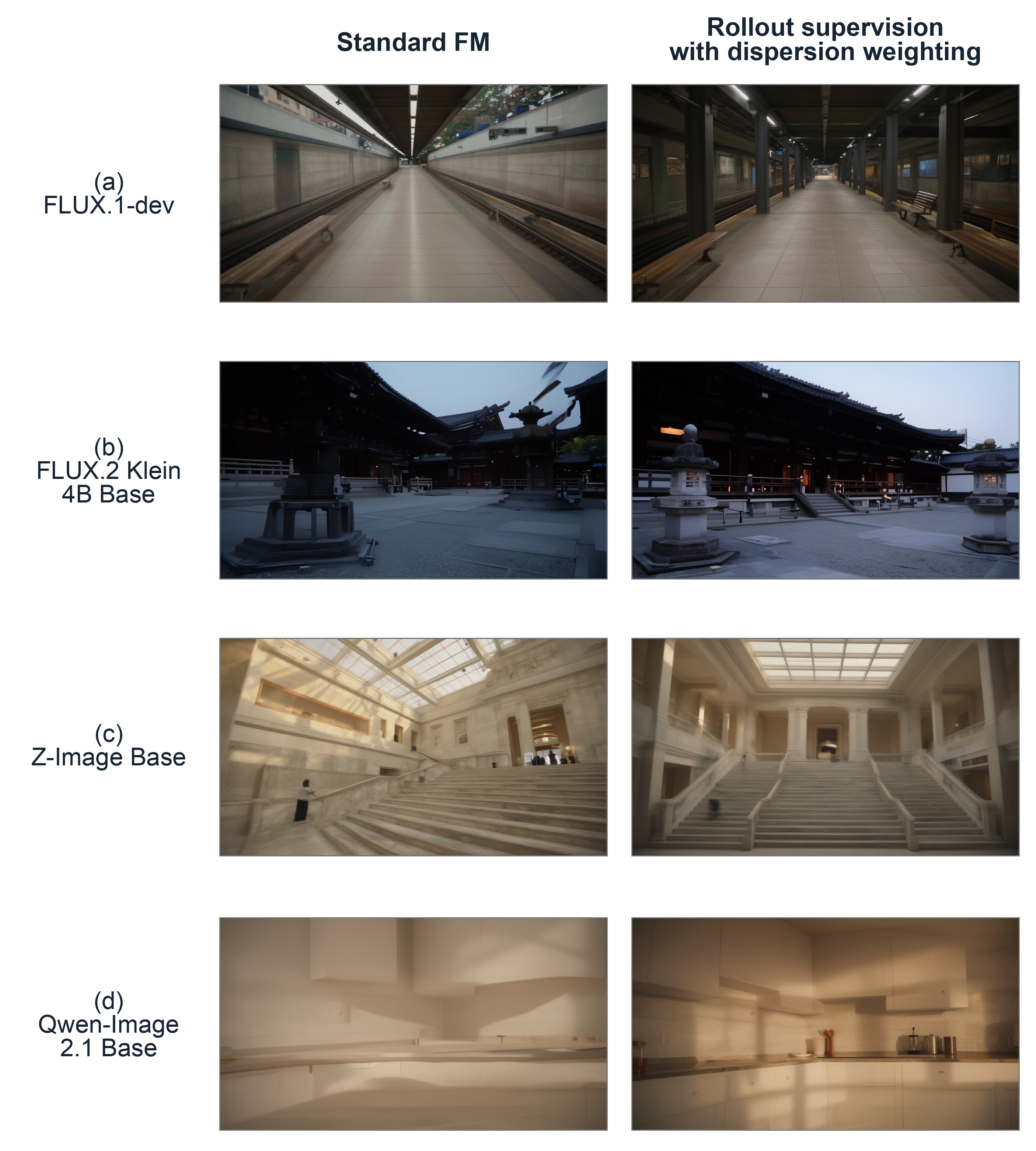}
  \caption{Images generated at eight Euler steps by (a) FLUX.1-dev, (b) FLUX.2 Klein 4B Base, (c) Z-Image Base and (d) Qwen-Image 2.1 Base. Within each row, standard FM (left) and rollout supervision with dispersion weighting (right) use the same sampling seed, inference settings and prompt. The prompts are listed in Appendix~\ref{sec:c}. The examples illustrate differences in scene structure and spatial relationships.}
  \label{fig:8}
\end{figure}

Relative to standard FM, dispersion-weighted rollout gives the largest average Clean-FID reductions for FLUX.2 Klein 4B and Z-Image. The two rollout variants have similar average reductions on Qwen-Image. Figure~\ref{fig:8} shows paired outputs. Appendix~\ref{sec:c} gives the generation prompt for each row.

\subsubsection{Rollout and Weighting Contrasts}\label{sec:6.2.2}

The rollout contrast defined in Section~\ref{sec:4.4} is negative for all 16 combinations in Table~\ref{tab:7}. Averaged across the four backbones, the reduction is 7.11 points at 8 steps, 6.01 at 12, 5.69 at 16, and 5.30 at 20. With mean reduction, rollout lowers the score by 6.21 points on average relative to pointwise training. With dispersion weighting, the corresponding reduction is 5.84 points. The overall mean reduction is 6.03 points.

Adding dispersion weighting to standard FM lowers Clean-FID in 12 of 16 pairs, by 0.72 points on average across all pairs. Under rollout training, weighting lowers it in 10 of 16 pairs, by 0.35 points on average. Averaging the two effects gives a reduction in 12 of 16 pairs and an overall mean reduction of 0.53 points. Weighting raises the score by 0.22 points on average at 8 steps and lowers it by 1.04 points at 16 steps. The interaction ranges from \ensuremath{-}2.23 to +2.95 points across the 16 pairs and averages +0.37.

Table~\ref{tab:8} gives the two main contrasts for each backbone and step budget. The interaction column averages across the four budgets for each backbone.

\begin{table}[htbp]
  \centering
  \caption{Main effects on Clean-FID in the two-factor design. Contrasts are calculated from the unrounded scores for each Euler step budget. A negative effect indicates lower Clean-FID. The final columns report the interaction averaged across the four budgets and the number of comparisons improved by the indicated factor.}
  \label{tab:8}
  \smallskip
  \small\setlength{\tabcolsep}{3pt}\renewcommand{\arraystretch}{1.10}
  \begin{tabularx}{\linewidth}{@{}>{\raggedright\arraybackslash}Xlrrrrrr@{}}
    \toprule
    Backbone & Effect & 8 steps & 12 steps & 16 steps & 20 steps & Mean $\Delta_{\mathrm{int}}$ & Improved \\
    \midrule
    Qwen-Image 2.1 Base & $\Delta_{\mathrm{roll}}$ & $-3.71$ & $-3.32$ & $-2.99$ & $-3.14$ & $+0.78$ & 4 \\
     & $\Delta_{\mathrm{disp}}$ & $+0.85$ & $-0.72$ & $-1.27$ & $-0.36$ &  & 3 \\
    \addlinespace[3pt]
    Z-Image Base & $\Delta_{\mathrm{roll}}$ & $-5.82$ & $-4.93$ & $-3.52$ & $-2.57$ & $-0.92$ & 4 \\
     & $\Delta_{\mathrm{disp}}$ & $-0.37$ & $-0.75$ & $-0.28$ & $-0.26$ &  & 4 \\
    \addlinespace[3pt]
    FLUX.1-dev & $\Delta_{\mathrm{roll}}$ & $-10.60$ & $-7.29$ & $-6.42$ & $-5.96$ & $+2.28$ & 4 \\
     & $\Delta_{\mathrm{disp}}$ & $+0.14$ & $+0.02$ & $-0.35$ & $-0.18$ &  & 2 \\
    \addlinespace[3pt]
    FLUX.2 Klein 4B Base & $\Delta_{\mathrm{roll}}$ & $-8.30$ & $-8.51$ & $-9.82$ & $-9.55$ & $-0.66$ & 4 \\
     & $\Delta_{\mathrm{disp}}$ & $+0.28$ & $-1.49$ & $-2.24$ & $-1.54$ &  & 3 \\
    \midrule
    All comparisons (mean) & $\Delta_{\mathrm{roll}}$ & $-7.11$ & $-6.01$ & $-5.69$ & $-5.30$ & $+0.37$ & 16 \\
     & $\Delta_{\mathrm{disp}}$ & $+0.22$ & $-0.73$ & $-1.04$ & $-0.58$ &  & 12 \\
    \bottomrule
  \end{tabularx}
\end{table}

\clearpage
\section{Discussion and Limitations}\label{sec:7}

The rollout spans one interval between neighboring sampling times. The analytical target measures the discrepancy from the conditional path for one data--noise pair. Trajectory-Consistent Flow Matching uses a related displacement objective for action generation, together with velocity regularization and RK4 inference \cite{ref8}. Here we use a two-step endpoint loss for fine-tuning and keep the original Euler sampler for generation.

The construction requires a velocity model, a differentiable update, and an analytical target for the data--noise pair. Our experiments cover six flow-matching backbones with deterministic Euler sampling at 8, 12, 16, and 20 steps. Extensions to stochastic samplers, higher-order solvers, and other prediction parameterizations require separate evaluation.

During training, we run a local two-step rollout from an analytical starting state. We use the nominal time encoding without estimating an effective time for the model-generated state. The two local errors can partially cancel at the endpoint, so we retain the original pointwise loss alongside the endpoint objective.

For images, rollout training lowers in-domain Clean-FID at both settings of the error reduction across all four budgets. In the video experiments, the weighting and rollout contrasts vary with the metric and backbone. For example, on LTX-2 at 20 steps, combining the two gives the largest background-consistency score even though the average rollout contrast on that metric is negative.

The rollout configurations change the intermediate input, training target, and computational cost together. The pointwise and rollout configurations also use different timestep-selection rules. A baseline that exactly matches the rollout starting-time distribution would control this possible difference. Comparing analytical and model-generated intermediate states, detaching the first update during backpropagation, and matching the training computation would further distinguish possible sources of the observed gains.

Each training configuration uses one seed (42). The 200 image-generation prompts and Clean-FID reference statistics come from the image training set. The video evaluation uses three sampling seeds for each of 100 fixed conditions. Of the 100 conditioning frames, 23 match training first frames pixel for pixel. None of the 100 prompts matches a training caption verbatim. These checks do not establish whether the other 77 frames are independent of the training videos. Reusing these inputs across configurations makes the comparisons paired, but leaves performance on unseen prompts and conditions open. The three video sampling seeds do not measure variability across training runs.

The video metrics also distinguish different kinds of change. For both rollout variants, higher consistency and smoothness on Wan2.2-TI2V-5B coincide with lower dynamic degree. On LTX-2, dispersion-weighted rollout increases background consistency at every budget, while standard FM gives the highest motion smoothness. A gain on either measure is therefore insufficient to establish an overall gain in video quality.

\section{Conclusion}\label{sec:8}

Under our in-domain evaluation, rollout training lowers Clean-FID across four image backbones at all four step budgets. Averaged over both error reductions, the mean gap between rollout and pointwise training is 6.03 points. The mean gap for adding dispersion weighting is 0.53 points. On Wan2.2-TI2V-5B, both rollout variants improve consistency and smoothness while reducing motion intensity. On LTX-2, dispersion-weighted rollout improves background consistency at every budget, with lower motion smoothness than standard flow matching.

The sampler used for generation can be retained when fine-tuning on a two-step endpoint. The results motivate testing which training changes account for the image gains under matched timestep sampling and computation. Repeating training across seeds and evaluating held-out inputs would establish how far the results transfer beyond the distributions studied here.

\section*{Data and Code Availability}
The training and evaluation datasets used in this study are publicly available. The corresponding author can provide access information and handles requests for the fine-tuned checkpoints, subject to the terms of the source materials and base models. The authors retain an archive of the modified DiffSynth-Studio source and evaluation scripts. A public repository for these modifications has yet to be established. The archived video evaluation records contain aggregate scores from VBench revision \texttt{fd18b3d0}. The archive does not include per-sample scores, the original evaluation command, or the aggregation script.
\section*{Use of Generative AI}
Figures~\ref{fig:4} and~\ref{fig:6} use Wan2.2-TI2V-5B and LTX-2, respectively, to compare video frames generated under two training configurations from the same conditioning first frame. Figure~\ref{fig:8} compares images generated from matched prompts by FLUX.1-dev, FLUX.2 Klein 4B Base, Z-Image Base and Qwen-Image 2.1 Base. We drew the diagrams and metric plots with Matplotlib using the VBench scores in Tables~\ref{tab:4} and~\ref{tab:5} and the full-precision Clean-FID scores summarized in Table~\ref{tab:7}. We used FFmpeg to extract video frames and Pillow to assemble the paired examples.

OpenAI Codex assisted with English-language revision, conversion to \LaTeX{}, and consistency checks against existing tables and code during preparation of this preprint.
\appendix
\setcounter{figure}{0}\setcounter{table}{0}
\renewcommand{\thefigure}{A\arabic{figure}}
\renewcommand{\thetable}{A\arabic{table}}
\renewcommand{\theHfigure}{app.\arabic{figure}}
\renewcommand{\theHtable}{app.\arabic{table}}

\section{Dimension-Wise Dispersion Weighting}\label{sec:a}

\begin{figure}[htbp]
  \centering
  \includegraphics[width=\linewidth,height=.56\textheight,keepaspectratio]{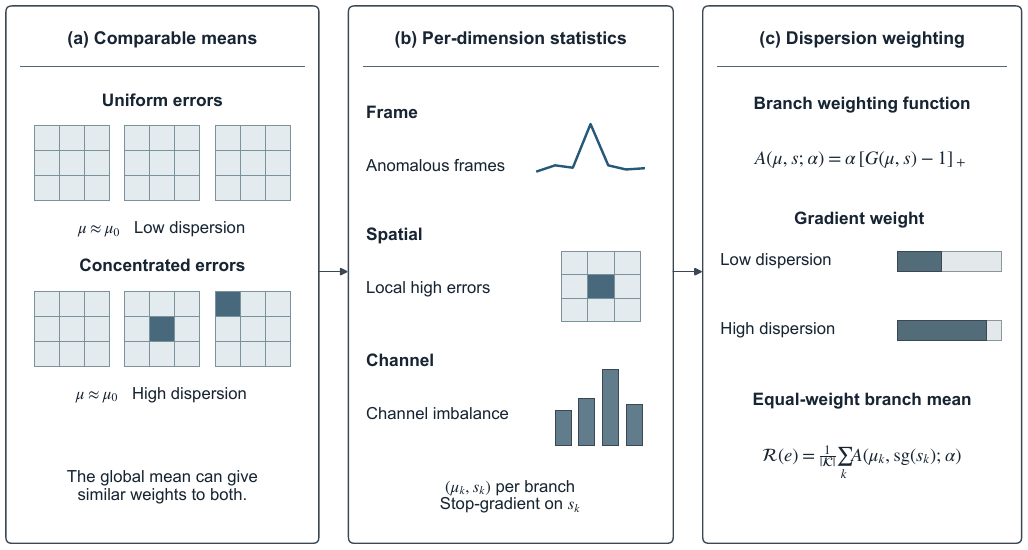}
  \caption{Panels (a)--(c) show errors with comparable means, statistics along the frame, spatial and channel dimensions, and dispersion weighting, respectively. Each branch uses stop-gradient axis-wise dispersion to reweight the gradient of the mean error before equal-weight aggregation. This emphasizes concentrated errors but does not directly minimize variance.}
  \label{fig:a1}
\end{figure}

\subsection{Aggregation Function and Gradient}\label{sec:a.1}

For mean error \(\mu\) and axis-wise standard deviation \(s\), define
\begin{equation}\label{eq:18}
G(\mu,s) = \left[ (1 + \mu + s)^{2}(1 + \mu)(1 + s) \right]^{1/4},
\end{equation}

and
\begin{equation}\label{eq:19}
A(\mu,s;\alpha) = \alpha[ G(\mu,s) - 1]_{+}.
\end{equation}

Near the origin,
\begin{equation}\label{eq:20}
G(\mu,s) = 1 + \frac{3}{4}(\mu + s) + \mathcal{O}(\mu^{2} + \mu s + s^{2}),
\end{equation}

For nonnegative errors, \(\alpha=4/3\) gives a unit first-order response to either argument at the origin. During training, the dispersion \(s\) is held fixed for differentiation. With \(\operatorname{sg}\) denoting stop-gradient, the derivative on the active branch is
\begin{equation}\label{eq:21}
\frac{\partial A(\mu,\operatorname{sg}(s);\alpha)}{\partial\mu} = \alpha G(\mu,s)\left[ \frac{1}{2(1 + \mu + s)} + \frac{1}{4(1 + \mu)} \right].
\end{equation}

Thus, dispersion changes the gradient weight of the mean error but is not directly minimized.

\subsection{Per-Dimension Statistics}\label{sec:a.2}

Let \(L = \rho(e)\) be the elementwise error map. For video, \(L \in {\mathbb{R}}^{B \times C \times F \times H \times W}\) and
\begin{equation}\label{eq:22}
m_{b,f} = \operatorname{mean}_{c,h,w}L_{b,c,f,h,w}.
\end{equation}

All statistics are computed within a sample. We use the population standard deviation (no degrees-of-freedom correction). Table~\ref{tab:a1} specifies the axes for each branch.

\begin{table}[htbp]
  \centering
  \caption{Branches used to compute the dispersion-weighted error reduction.}
  \label{tab:a1}
  \smallskip
  \small\setlength{\tabcolsep}{4pt}\renewcommand{\arraystretch}{1.10}
  \begin{tabularx}{\linewidth}{@{}l>{\raggedright\arraybackslash}p{0.22\linewidth}>{\raggedright\arraybackslash}p{0.3\linewidth}>{\raggedright\arraybackslash}X@{}}
    \toprule
    Branch & Mean $\mu_k$ & Standard deviation $s_k$ & Within-branch reduction \\
    \midrule
    Spatial & Per-frame $m_{b,f}$ & Over $H \times W$ after channel averaging & Mean over frames \\
    Channel & Per-frame $m_{b,f}$ & Over $C$ after spatial averaging & Mean over frames \\
    Frame & Per-sample all-frame mean & Over the $F$ values of $m_{b,f}$ & Sample-level result \\
    \bottomrule
  \end{tabularx}
\end{table}

The dispersion weighting is
\begin{equation}\label{eq:23}
R(e)=\frac{1}{|\mathcal{K}|}\sum_{k\in\mathcal{K}}A(\mu_k,\operatorname{sg}(s_k);\alpha).
\end{equation}

Image models use spatial and channel branches. Video models additionally use the frame branch. Branches are averaged within each sample, followed by the batch mean. The fixed conditioning frame is removed before constructing \(L\).

\section{Parameterization, Error Expansion, and Schedule Details}\label{sec:b}

\subsection{Error Expansion for Linear Flow}\label{sec:b.1}

For linear flow with Euler updates, define
\begin{equation}\label{eq:24}
v^{\star} = \epsilon - x_{0}
\end{equation}

\begin{equation}\label{eq:25}
e_{t} = v_{\theta}(x_{t},t,c) - v^{\star}
\end{equation}

\begin{equation}\label{eq:26}
e_{u} = v_{\theta}(\tilde{x}_{u},u,c) - v^{\star}
\end{equation}

Then the two-step endpoint error is
\begin{equation}\label{eq:27}
\begin{aligned}
\tilde{x}_{u} & = x_{u} - (t - u)e_{t} \\
\tilde{x}_{s}^{\mathrm{two}} - x_{s}^{\star} & = - (t - u)e_{t} - (u - s)e_{u}
\end{aligned}
\end{equation}

Because \(e_{u}\) is evaluated at the model-generated state \(\tilde{x}_{u}\), the first-step error affects the endpoint both explicitly through \(- (t - u)e_{t}\) and implicitly through the second model input.

\subsection{Rollout Residual Aggregation at Time s}\label{sec:b.2}

Let \(e_{s} = \tilde{x}_{s}^{\mathrm{two}} - x_{s}^{\star}\) and let \(\sigma_{s}\) be the endpoint noise strength. We use
\begin{equation}\label{eq:28}
\begin{aligned}
c(s) & = c_{0} + \frac{1 - c_{0}}{\left[ 1 + \sigma_{s}/\max\left( 1 - \sigma_{s},10^{- 6} \right) \right]^{2}} \\
c_{0} & = 0.01
\end{aligned}
\end{equation}

\begin{equation}\label{eq:29}
\rho_s(e)=2c(s)^2\!\left[\sqrt{1+\frac{e^2}{c(s)^2}}-1\right].
\end{equation}

\begin{equation}\label{eq:30}
T = \operatorname{mean}[\rho_{s}(e_{s})].
\end{equation}

For the rollout-alignment term T, the dispersion weighting replaces only the final mean aggregation; its elementwise error map remains \(\rho_{s}(e_{s})\).

\subsection{Rollout Windows and Schedulers}\label{sec:b.3}

The rollout sampler tries base schedules with 4 to 20 intervals in random order. It appends the terminal zero to the noise levels for each candidate schedule and maps these nodes to their nearest training-grid levels. It chooses the first schedule with an eligible interval, then samples uniformly among its eligible intervals. An eligible interval lies within the allowed training range and contains at least one internal grid point. The intermediate time \(u\) is the available internal point nearest to \((\sigma(t)+\sigma(s))/2\). The model then uses its native time encoding. At inference, we run the original Euler sampler for 8, 12, 16, or 20 steps without inserting the training midpoint.

\section{Generation Prompts for the Qualitative Examples}\label{sec:c}

\begin{table}[htbp]
  \centering
  \caption{Generation prompts for the paired examples in Figure~\ref{fig:8}, listed from top to bottom.}
  \label{tab:a2}
  \smallskip
  \small\setlength{\tabcolsep}{4pt}\renewcommand{\arraystretch}{1.10}
  \begin{tabularx}{\linewidth}{@{}l>{\raggedright\arraybackslash}p{0.23\linewidth}>{\raggedright\arraybackslash}X@{}}
    \toprule
    Figure~\ref{fig:8} row & Backbone & Generation prompt \\
    \midrule
    1 (top) & FLUX.1-dev & A symmetrical architectural view shows a tiled subway platform with empty benches and receding lights at dusk with subtle ambient light. \\
    2 & FLUX.2 Klein 4B Base & A carefully framed perspective shows a traditional timber temple courtyard with stone lanterns at dusk with subtle ambient light. \\
    3 & Z-Image Base & A wide establishing view shows a museum atrium with a skylight and broad marble staircases in warm late-afternoon sunlight. \\
    4 (bottom) & Qwen-Image 2.1 Base & A low-angle wide view shows a sunlit kitchen with pale cabinets and a stone countertop in warm late-afternoon sunlight. \\
    \bottomrule
  \end{tabularx}
\end{table}

Table~\ref{tab:a2} reproduces the prompts verbatim in the order of the rows in Figure~\ref{fig:8}. Within each row, standard FM and rollout supervision with dispersion weighting use the same text prompt, sampling seed, and inference settings. All examples were generated at eight Euler steps.

\end{document}